%% file: main.tex
\documentclass[11pt]{article}

\usepackage{amsmath,amssymb, graphicx, hyperref}
\usepackage{booktabs, enumitem}
\usepackage[preprint]{neurips_2023}

\title{Interpreting Learned Self-Organization in Neural Particle Automata: Analysis and Visualization of Internal Dynamics}

\author{%
  Hyunsoo Kim\thanks{Both authors contributed equally to this work.} \\
  School of Computing\\
  KAIST\\
  Daejeon, Republic of Korea \\
  \texttt{khskhs@kaist.ac.kr} \\
  \And
  Woojoo Lee\footnotemark[1] \\
  Department of Mathematical Sciences\\
  KAIST\\
  Daejeon, Republic of Korea \\
  \texttt{woojoo.lee@kaist.ac.kr} \\
  \AND
  Rafsan Habibullayev \\
  School of Computing\\
  KAIST\\
  Daejeon, Republic of Korea \\
  \texttt{rafsan2005@kaist.ac.kr} \\
  \And
  Jinah Park\thanks{Corresponding author.}\\
  School of Computing\\
  KAIST\\
  Daejeon, Republic of Korea \\
  \texttt{jinahpark@kaist.ac.kr} \\
}

\begin{document}

\maketitle

\begin{abstract}
Neural Cellular Automata (NCA), Neural Particle Automata (NPA), and other learnable cellular automata architectures offer a new paradigm for designing self-organizing systems by optimizing local update rules directly from task objectives. 
Although these models can learn local interactions that produce complex global patterns nearly impossible to design by hand, how local interactions give rise to global behavior remains poorly understood. 
In this work, we investigate the internal state dynamics of NPA, whose continuous spatiotemporal updates operate directly on spatial points, to analyze and visualize how learned self-organization solves 2D and 3D point-cloud classification tasks. 
Alongside two real-world benchmarks (PointMNIST and SHREC11), we introduce LOOPS, a synthetic dataset of curves with varying topologies designed so that classification requires aggregating global structure rather than relying on local cues alone. 
Using a sliced Wasserstein distance framework (including a time-integrated metric), we quantitatively track internal state distributions over time and reveal interpretable dynamical behaviors, including progressive, class-dependent separation. 
Complementarily, we project latent trajectories using UMAP and build an interactive visualization tool linking latent state space to spatial coordinates, uncovering the unsupervised emergence of meso-scale geometric features. 
Across both synthetic and real-world datasets, our results demonstrate hierarchical feature development over continuous time and space---from local geometry to meso-scale structures and, ultimately, global class-specific representations---advancing mechanistic interpretability for NPA and other learnable self-organizing models.
\end{abstract}


\input{sections/10-intro}
\input{sections/20-related-works}

\input{sections/30-method}

\input{sections/40-synthetic}
\input{sections/50-real}
\input{sections/60-conclusion}

\bibliographystyle{plainnat}
\bibliography{Bibliography}

\appendix

\input{sections/A0-appendix}
\input{sections/B0-appendix}
\input{sections/C0-appendix}

\end{document}

%% file: sections/10-intro.tex
\section{Introduction}

Self-organization refers to a process in which interactions among a system's components give rise to global patterns, functions, or behaviors without explicit centralized control~\citep{gershenson2025self}. 
It occurs across a wide range of natural phenomena, including crystallization and molecular self-assembly~\citep{whitesides2002self}, as well as biological phenomena such as morphogenesis and collective animal behavior~\citep{CamazineDeneubourgFranksSneydTheraulazBonabeau+2001}. 
Even when local interactions are simple, predicting the global behaviors that emerge from them can be challenging.
Designing self-organizing systems presents a related challenge, as it requires identifying local interaction rules that lead to a desired global outcome~\citep{hamann2016hybrid}.

Recent advances in machine learning offer new ways to study self-organization.
Instead of designing local interaction rules by hand, we can optimize them to produce desired global outcomes.
Neural Cellular Automata (NCA)~\citep{mordvintsev2020growing} use a small neural network to define each cell’s update rule and can be trained to generate complex patterns and behaviors.
This approach provides a powerful means of constructing self-organizing systems, but the learned local interactions can be difficult to interpret, leaving open the question of how they lead to global patterns.

Understanding how local interactions lead to global patterns is closely related to a broader question in neural network research: how can we uncover the internal processes underlying learned behaviors? 
Modern neural networks show remarkable performance but often remain opaque, making it difficult to understand their internal computations. 
Mechanistic interpretability addresses this challenge by reverse-engineering networks into human-understandable computational mechanisms~\citep{olah2020zoom, elhage2021mathematical, cunningham2023sparse}.
One way to investigate such processes is to examine how internal representations evolve over the course of computation. 
For learned self-organizing systems, understanding this evolution further requires accounting for the spatial organization and interactions of their components.

Neural Particle Automata (NPA)~\citep{kim2026neural} provide a model for studying these spatiotemporal dynamics.
NPA formulates neural computation as a partial differential equation (PDE) over internal states, yielding a trajectory of states rather than isolated snapshots. 
Although NPA does not by itself resolve the interpretability problem, its explicit iterative dynamics provide a dense set of observable states through which the evolution of learned representations can be examined. 
Moreover, because this PDE formulation models continuous evolution across both time and space while preserving the spatial organization of internal states, it allows us to directly analyze not only how representations change over time, but also how they self-organize in space.

In this setting, we ask how local interactions progressively shape representations during classification.
Specifically, how does the evolution of internal-state distributions differ across classes, and what spatial structures emerge at intermediate scales?
To address these questions, we combine quantitative comparisons of state distributions with interactive visualizations of their evolution.

Our core contributions are as follows.
\begin{itemize}[itemsep=1pt]
    \item We introduce a sliced Wasserstein-based measure for comparing internal-state distributions and use it to characterize how their evolution differs across classes.
    \item We develop a visualization framework for internal-state trajectories based on dimensionality reduction and use it to examine intermediate-scale structures that emerge during classification.
\end{itemize}

We evaluate our approach on three classification datasets: a synthetic dataset of loops with different topologies, referred to as LOOPS, and two real-world datasets, PointMNIST and SHREC11. 
Across these datasets, our quantitative measure reveals class-dependent differences in the evolution of internal states, and our visualizations further illustrate these differences over time.
We also observe the emergence of geometric features at the mesoscale during the intermediate stages of classification.

%% file: sections/20-related-works.tex
\section{Related works}

\subsection{Learned self-organization}
Early work on learned self-organization relies on evolutionary algorithms to discover local rules for global tasks, such as evolving cellular automata for global computation~\citep{mitchell1994evolving}. 
Evolutionary methods have also been applied to morphogenesis, where evolved cellular programs grow multicellular patterns capable of self-regulation and self-repair~\citep{miller2004evolving}. 
In contrast to these approaches based on evolutionary search, a more recent line of work uses gradient-based optimization to learn differentiable local update rules directly from task objectives.

Neural Cellular Automata (NCA) exemplify this gradient-based approach, using neural networks to define differentiable local update rules.
First proposed for the image domain~\citep{mordvintsev2020growing}, the NCA architecture has since been adapted to mesh~\citep{pajouheshgar2024mesh}, graph~\citep{grattarola2021learning}, and point~\citep{kim2025train} domains.
These architectures have been used in texture synthesis~\citep{larsson2025mokume}, segmentation~\citep{kalkhof2023med}, and shape generation~\citep{zhang2021learning}.

Neural Particle Automata~\citep{kim2026neural} further extend NCA from static points on Cartesian space to points that are dynamic or defined on manifolds. 
The architecture iteratively applies two stages: perception for each node to perceive its local neighborhood using smoothed particle hydrodynamics (SPH) operators, and adaptation for each node to update its state using a neural function.
Due to its local and iterative updates, similar to NCA~\citep{pajouheshgar2024noisenca}, NPA can be interpreted as a discretization of a PDE for the internal state $s$ of a point:
\begin{align} \label{eq:npa-pde}
\frac{\partial s}{\partial t} = f_\theta(s, \tilde{s}, \nabla s, \nabla \rho).
\end{align}
Here, $\tilde{s}$ is a smoothed average of neighboring point states, $\nabla s$ is a local gradient of the state, and $\nabla \rho$ is a local gradient of the point density.
These local properties are evaluated using SPH operators, which have well-established convergence properties in numerical analysis and are robust to irregular point distributions \citep{fulk1994sph,zhu2015numerical}.

\subsection{Inner workings of neural networks}

Early work on neural network interpretability approaches the problem through post-hoc analysis of the input patterns or hidden representations that the network has learned to associate with the given outputs.
DeConvNet~\citep{zeiler2014visualizing} and DeepDream~\citep{mordvintsev2015inceptionism} synthesize the inputs that maximally activate individual convolutional filters. 
The resulting images reveal the low-level visual features each unit has learned to detect.
Gradient-based saliency~\citep{simonyan2013deep} and attention-based saliency~\citep{dosovitskiy2020image,brocki2023class} propagate prediction scores or attention weights back to the input to localize the regions that drive a given output.
A more recent line of work, mechanistic interpretability, instead seeks an algorithmic account of model behavior by reverse-engineering the computations performed by individual neurons and their connections, using techniques such as sparse autoencoders~\citep{cunningham2023sparse} and circuit analysis~\citep{olah2020zoom, elhage2021mathematical}.
For a comprehensive review, we refer readers to the recent survey by Somvanshi et al.~\citep{somvanshi2026bridging}.

\subsection{Analysis of internal dynamics}

A complementary perspective recasts neural network computation as a continuous dynamical process, in which the hidden state follows a smooth trajectory through latent space rather than being transformed at discrete layers.
Neural ODEs~\citep{chen2018neural} reinterpret the residual updates of a ResNet as the forward Euler discretization of an ordinary differential equation $dz/dt = f_\theta(z, t)$, where the network $f_\theta$ specifies the vector field and depth is replaced by integration time.
Score-based diffusion models~\citep{song2020score} extend this continuous-time view to generation, where
the denoising process becomes a reverse-time stochastic differential equation.

Recent work by Biroli et al.~\citep{biroli2024dynamical} analyzes the backward diffusion process as a dynamical system. 
In their analysis, the generative trajectory exhibits three regimes: a noise-dominated phase, a symmetry-breaking speciation, and a collapse to the learned manifold.
This example shows that a smooth latent trajectory exposes the model's computation and decision-making more transparently than a sequence of discrete transformations.

In this work, we analyze the internal state dynamics of NPA to understand the mechanisms underlying its behavior.

%% file: sections/30-method.tex
\section{Experimental setup and methods} \label{sec:method}

In this section, we describe the experimental setup and the methods used to analyze and visualize the model's internal dynamics. Section \ref{sec:method:model} presents the model architecture and training specifications for self-classification via NPA. We introduce a time-integrated metric based on the sliced Wasserstein distance to quantify the internal dynamics in Section \ref{sec:method:quantitive}, and design a visualization application for exploring the model's self-organizing dynamics in Section \ref{sec:method:vis}. These methods are applied to both synthetic (Section \ref{sec:synthetic}) and real-world datasets (Section \ref{sec:real}). %

\subsection{Modeling self-classification via NPA} \label{sec:method:model}
Our methodology investigates how decisions emerge from the underlying PDE model~\eqref{eq:npa-pde} by analyzing NPA's spatiotemporal continuity. 
Rather than treating internal states as discrete layer-wise snapshots, we capture their continuous evolution across update steps. 
We employ two approaches: (a) quantitative analysis using the sliced Wasserstein distance to measure class separation over time, and (b) qualitative visualization via dimensionality reduction and interactive exploration to decode the semantics of evolving internal states. 
Together, these techniques enable us to trace interpretable decision-making trajectories and identify geometric features that arise from self-organizing dynamics through NPA's local and iterative interactions.

\begin{figure}
    \centering
    \includegraphics[width=\linewidth]{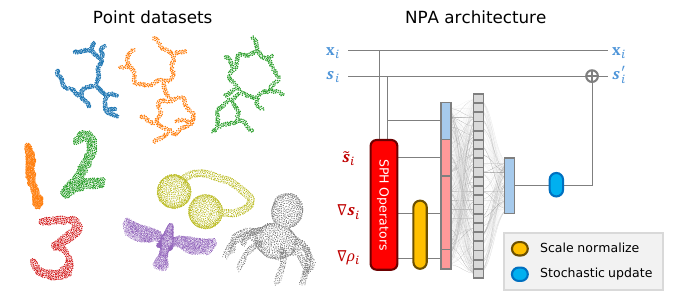}
    \caption{(Left) Classification datasets used in this paper. (Right) The single update step of NPA for static point cloud classification. }
    \label{fig:architecture}
\end{figure}

To train the classification using NPA, we follow the model setup for self-classifying point clouds using NPA~\citep{kim2026neural}.
The trained model operates on 2D or 3D points $x_i$, each with a 16D or 32D internal state $s_i$, and obtains the classification output $o_i$ through a two-layer MLP $g_\theta(s_i)$.   
\autoref{fig:architecture} schematically depicts the single update step of NPA, which is expressed as
\begin{align} \label{eq:npa-adaptation}
    s_i \gets s_i + \delta_i \Delta t f_\theta (z_i),
\end{align}
where $s_i$ is the internal state of a single point and $z_i = [s_i, \tilde{s}_i, \nabla s_i, \nabla \rho_i]$ is the SPH perception vector of the point, consisting of $s_i$, SPH smoothing $\tilde{s}_i$, SPH gradient $\nabla s_i$, and the density gradient $\nabla \rho_i$ at $x_i$. 
$\delta_i \sim {\rm Bernoulli}(p_{update})$ is a binary stochastic update mask that allows the model to be trained with asynchronous updates, and $\Delta t$ is a timestep, derived from a forward-Euler discretization of the PDE~\eqref{eq:npa-pde}.
By repeatedly applying this update step, the internal states $s_i$ evolve over time and the classification outputs $o_i$ are obtained from $s_i$.
During training, we use $p_{update}=0.5$ and $\Delta t=1$.
These parameters can be changed during inference; for example, $p_{update}=1, \Delta t = 1/8$, so that the dynamics show more continuous changes in the internal states.

\subsection{Measuring self-organizing dynamics}
\label{sec:method:quantitive} 

We characterize how internal states of points evolve in feature space throughout the classification process, including their separation, convergence, and transitional behaviors. 
To quantitatively describe these dynamics, we employ the sliced Wasserstein distance as a geometry-aware measure between the distributions of particle states. 
Furthermore, by aggregating the temporal distances using a phase-dependent weighting function, we obtain a similarity measure for comparing classes based on their dynamics. 

We model the collection of internal states as an empirical distribution in the feature space. 
The Wasserstein distance then provides a quantitative measure for comparing internal state distributions, accounting for their geometric structure. For two measures $\mu$ and $\nu$ on $\mathbb{R}^d$ and $p \geq 1$, the $p$-Wasserstein distance is defined by
\begin{align}
    W_p(\mu,\nu) = \left(\inf_{\gamma \in \Pi(\mu,\nu)} \int\|x-y\|^p d\gamma(x,y) \right)^{1/p},
\end{align}
where $\Pi(\mu,\nu)$ is the set of couplings of $\mu$ and $\nu$. Unlike pointwise measures such as the $L^2$ distance or Hellinger distance, Wasserstein distance incorporates the geometry of the underlying space through optimal transport \citep{peyre2019computational}. As a result, distributions that are spatially close can remain similar in the Wasserstein sense despite having disjoint supports.

However, direct computation of the Wasserstein distance becomes increasingly expensive in high-dimensional spaces. We thus consider the sliced Wasserstein distance \citep{bonneel2015sliced}, defined by
\begin{align} \label{def:method:SW}
    SW_p(\mu,\nu) = \left(\int_{\mathbb{S}^{d-1}} \left(W_p(P_\theta\#\mu,P_\theta\#\nu)\right)^p d\theta \right)^{1/p},
\end{align}
where $\mathbb{S}^{d-1}$ is the unit sphere in $\mathbb{R}^d$, $P_\theta(x) = \theta^{\mathsf{T}}x$ denotes the projection onto a one-dimensional subspace, and \(P_\theta\#\mu\) is the pushforward measure of $\mu$ under $P_\theta$. 
Since each projection is one-dimensional, the Wasserstein distance appearing in \eqref{def:method:SW} can be evaluated efficiently via sorting. 

We first evaluate the sliced Wasserstein distance between two distributions $\mu_t$ and $\nu_t$ at each time $t$ to quantify their temporal evolution. 
The resulting temporal distance profile provides insight into the dynamics throughout the classification process, revealing when class separation emerges and how closely different classes evolve over time.
To facilitate pairwise comparison across classes, we further aggregate the temporal distances over the entire time interval; specifically, we consider the time-integrated distance 
\begin{align} \label{def:method:D}
    D(\mu,\nu) = \int_0^T w(t)SW_p (\mu_t,\nu_t) dt.
\end{align}
This metric captures similarities between evolving state distributions while accounting for phase-dependent weighting. 
We employ a weighting function $w(t)$ that emphasizes the intermediate stage of the dynamics, where class separation is most pronounced. 

For the weighting function $w(t)$, we parametrize it as
\begin{align} \label{def:method:w}
    w(t) = \frac{t(T-t)^a}{C},
\end{align}
where $a$ is a shape parameter and $C$ is the normalization constant. A larger value of $a$ reflects earlier convergence of the classification dynamics. The weighting function may be interpreted as encoding a prior-like preference for the relative importance of different stages of the dynamics. See \autoref{appendix:w} for detailed analysis.

In practice, the sliced Wasserstein distance $SW_p$ is approximated by averaging over a finite set of random projection directions. In particular, we sample $N$ projection directions, using either uniform random sampling or the Sobol sequence. The time-integrated distance $D$ is evaluated by a discrete summation over the sampled time steps. Further implementation details are provided in \autoref{appendix:sampling}. 

\subsection{Visualizing self-organizing dynamics} \label{sec:method:vis}

To investigate the semantics of the local internal states, we develop a visualization application to show their evolution in a reduced-dimensional space.

In our work, we reduce the set of internal states $\mathbf{S} \subset \mathbb{R}^{16}$ onto a 2D space using UMAP~\citep{mcinnes2018umap}, rather than t-SNE or PCA.
While UMAP distorts the perceived distances between points, we find UMAP suitable for identifying clusters~\citep{jeon2025stop} within the internal state distribution and analyzing them.

To train a UMAP model, we uniformly sample $N$ points $\{s_i\}_{i=1,\dots, N}$ from the training range $\mathbf{S}_T \subset \mathbf{S}$, which consists of all internal states from the timesteps in $[t_m, t_M].$
We restrict the training timestep range to remove the redundant timesteps after the distribution converges.
We then add jitter $\epsilon_i \sim \mathcal{N}(\mathbf{0}, \sigma^2 \mathbf{I}_{16})$ to each sampled point for more robust manifold construction. 
The resulting point set $\{s_i + \epsilon_i\}$ is used for UMAP training.

\begin{figure}
    \centering
    \includegraphics[width=0.7\linewidth]{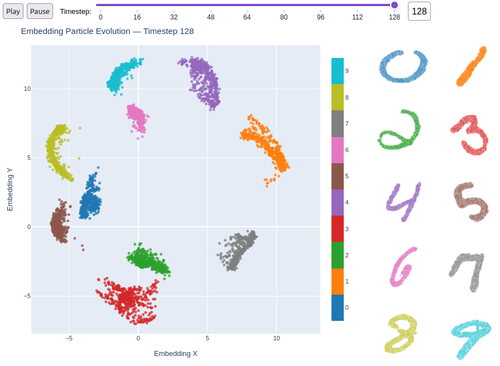}
    \caption{User interface of the interactive visualization application for inspecting internal state dynamics of the PointMNIST dataset.}
    \label{fig:app-ui}
\end{figure}

Furthermore, we design an interactive visualization application to investigate the correspondence between projected internal states and image points.
\autoref{fig:app-ui} shows the user interface of the application.
It consists of a state space map, a timestep slider, and image space maps.

The state space map shows the 2D coordinates derived with UMAP projection of the internal states during a chosen timestep. 
The timestep slider is placed on top of this map to allow users to choose between 128 timesteps. 
For a more comprehensive analysis of the evolution of internal states during inference, the right side of the app shows the image space maps.  
Points on the state space map can be traced back to their corresponding locations on the image space maps for their respective classes.
To do so, users can select an area using a lasso tool, which highlights the points within the chosen area in both maps.

%% file: sections/40-synthetic.tex
\section{Dynamics of self-organization on synthetic dataset} \label{sec:synthetic}

To study internal state dynamics during self-organization through local interactions, we create a synthetic dataset in which classification depends on the global structure of a curve.

\subsection{2D topological curves - LOOPS}

\begin{figure}
    \centering
    \includegraphics[width=0.9\linewidth, trim=2cm 0pt 2.5cm 0pt, clip]{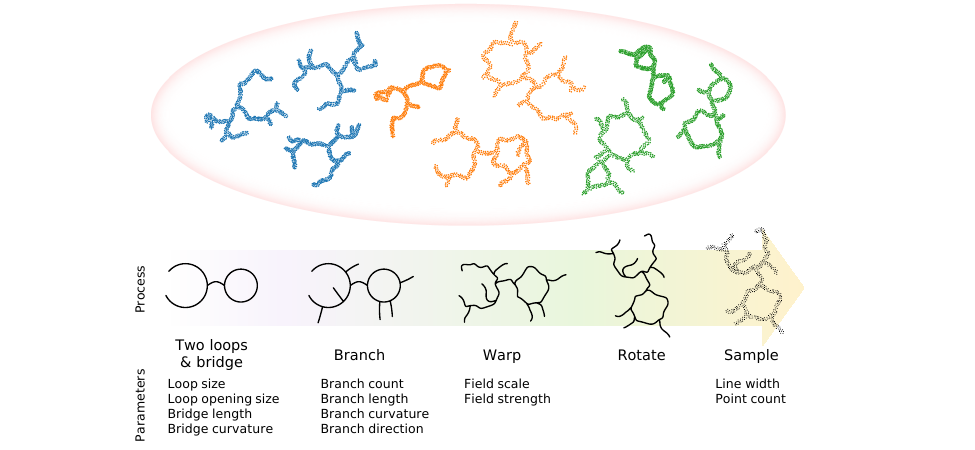}
    \caption{(Top) Our LOOPS synthetic dataset consists of connected curves containing zero (blue), one (orange), or two (green) closed loops. (Bottom) The dataset synthesis process, with parameters controlling the shapes and their appearance.}
    \label{fig:LOOPS-dataset}
\end{figure}

Our synthetic dataset, LOOPS, shown in \autoref{fig:LOOPS-dataset}, consists of connected curves containing zero, one, or two closed loops.
It is designed to make the class difficult to determine from local patches alone.
To construct each curve, we begin with two loops, each of which may be open or closed, connected by a bridge.
We then add branches so that endpoints can also arise in curves containing closed loops, making them less conclusive as local evidence.
Finally, we warp and rotate the curve to diversify its appearance.

The warping procedure is inspired by elastic deformation~\citep{simard2003best}.
We construct a random vector field $\phi$, which is generated using gradient noise~\citep{perlin1985image}, and iteratively advect the curve vertices $p$ through $\phi$ according to $\dot{p}(t) = \phi(p(t))$, in a manner similar to diffeomorphic deformation~\citep{ashburner2007fast}.
This preserves the topology of the curve, up to numerical errors.

To obtain the point representation, we sample $N$ points near the curve. We use rejection sampling to draw $8N$ points uniformly from the region within distance $d$ of the curve, then select $N$ of these points using farthest point sampling.

We generate 15,000 training instances and 3,000 test instances.
The dataset parameters are listed in \autoref{tab:LOOPS-parameters}.

\begin{table}[b]
    \centering
    \caption{LOOPS dataset synthesis configuration. Here, $U\{a_1,\dots,a_n\}$ denotes a discrete uniform distribution on the set $\{a_1,\dots,a_n\}$, and $U[a_l,a_r]$ denotes a continuous uniform distribution on the closed interval $[a_l,a_r]$.}
    \label{tab:LOOPS-parameters}
    \begin{tabular}{ll@{\qquad}ll}
        \toprule
        \textbf{Parameter} & \textbf{Value} & \textbf{Parameter} & \textbf{Value} \\
        \midrule
        Loop size & $U\{0.6, 0.9, 1.2\}$ &
            Warp field scale & $0.4$ \\
        Loop opening size & $U[0.25, 0.5]$ &
            Warp field strength & $0.2$ \\
        Bridge length & $U[0.3, 0.6]$ &
            Warp integration steps & $32$ \\
        Bridge height / length & $U[-0.3, 0.3]$ & & \\
        \midrule
        Branch count & $U\{4,5,\dots,8\}$ &
            Points per instance, $N$ & $512$ \\
        Branch length & $U[0.2, 0.5]$ &
            Sampling distance, $d$ & $0.05$ \\
        Minimum branch spacing & $0.25$ & & \\
        Inward branch probability & $0.2$ & & \\
        \bottomrule
    \end{tabular}
\end{table}

\begin{figure}
    \centering
    \includegraphics[width=\linewidth]{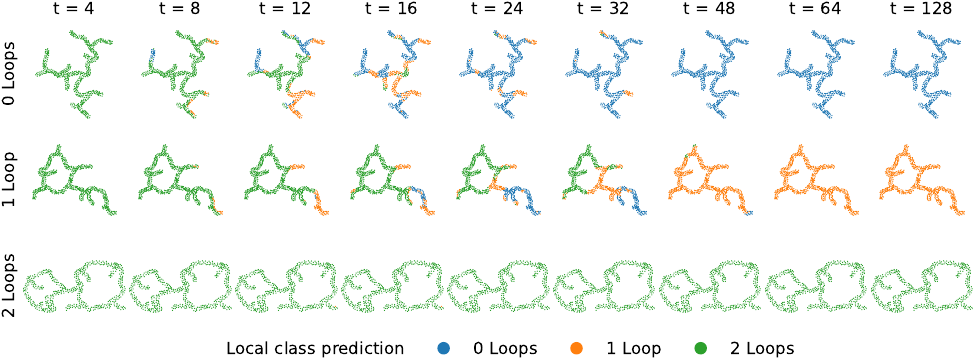}
    \caption{LOOPS test data classification example.}
    \label{fig:classification_LOOPS}
\end{figure}

When trained on the LOOPS training dataset, the NPA model achieved 96.50\% global classification accuracy on 3,000 test samples after 128 steps.
\autoref{fig:classification_LOOPS} shows the evolution of local class prediction during the inference.

We extract the internal states over time for the test dataset with stochastic update disabled and smaller timestep ($p_{update} = 1, \Delta t = 1/8$) than that used during training (see \autoref{sec:method:model}), to obtain high-resolution temporal dynamics of the internal states.
We randomly select 100 instances per class, 300 instances in total, for analysis.

\subsubsection{Analysis of internal state dynamics}

\begin{figure}
    \centering
    \includegraphics{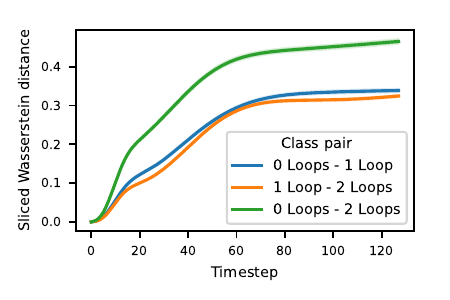}
    \includegraphics{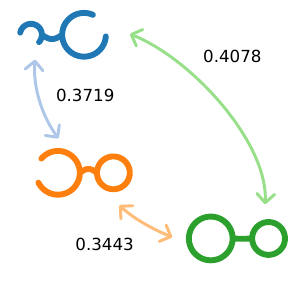}
    \caption{(Left) Sliced Wasserstein distance over time $[0, 127]$ between each pair of classes of LOOPS. (Right) Time-integrated distance $D$ between each pair of classes of LOOPS.}
    \label{fig:pairwise_distance_LOOPS}
\end{figure}

We compute the sliced Wasserstein distances over time and time-integrated distances $D$ between 3 classes (see \autoref{sec:method:quantitive}).
The distances over time (\autoref{fig:pairwise_distance_LOOPS}, left) show the two rapid separations around $t=8$ and $t=36$.
This two-stage separation indicates that the classification is not entirely determined by local features, i.e., non-local, meso-scale features arise during inference.
In our LOOPS dataset, these features are likely the topological properties of open or closed curve.
The time-integrated sliced Wasserstein distances $D$, computed with the weighting parameter $a=7$ (\autoref{fig:pairwise_distance_LOOPS}, right), also match the intuitive similarity between classes; for example, 0 Loops is closer to 1 Loop than 2 Loops.

\subsubsection{Visualization of internal state semantics}

\begin{figure}[tp]
    \centering
    \includegraphics[width=\linewidth]{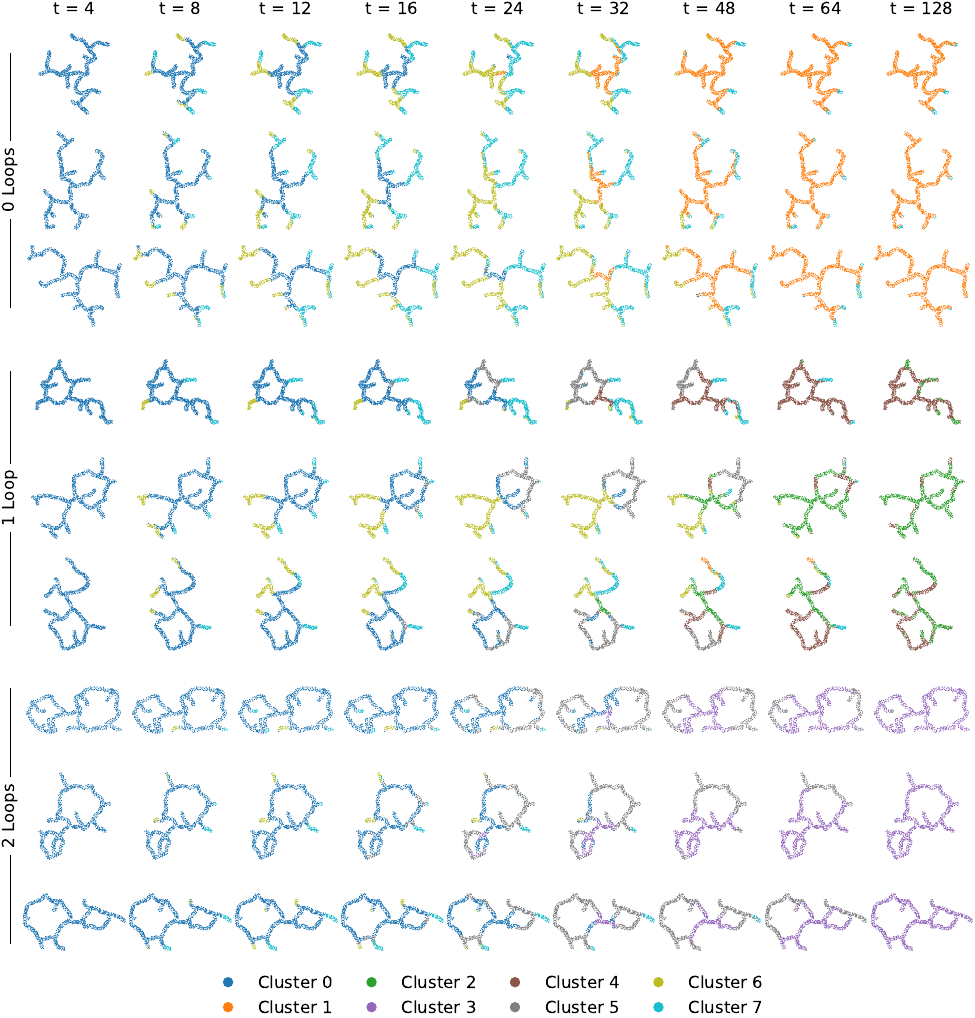}
    \caption{Internal state evolution of LOOPS classification, colored by eight K-means clusters of internal state distribution.}
    \label{fig:loops_clusters}
\end{figure}

To visualize the internal states during inference, we group them into eight clusters using K-means clustering.
\autoref{fig:loops_clusters} shows the inference steps, similar to \autoref{fig:classification_LOOPS}, but visualizes the clusters of internal states at each point instead of class outputs.
The figure allows us to associate clusters of internal states with geometric features.
For example, Clusters 6 and 7 emerge from the endpoints and spread over the curve, suggesting that they correspond to evidence of an open curve.
Similarly, Cluster 5 emerges from closed loops around $t=16$ and spreads over the loop, suggesting that it corresponds to evidence of a closed loop.
Around $t=32$, Clusters 1, 2, 3, and 4 emerge from the central bridge and spread over the regions occupied by Clusters 5, 6, and 7. Furthermore, this indicates that Cluster 1 corresponds to the class label 0 Loops, Clusters 2 and 4 collectively correspond to 1 Loop, and Cluster 3 corresponds to 2 Loops.

\begin{figure}
    \centering
    \includegraphics[width=0.32\linewidth]{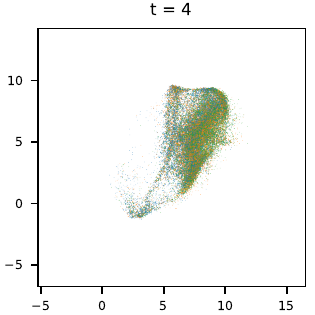}
    \includegraphics[width=0.32\linewidth]{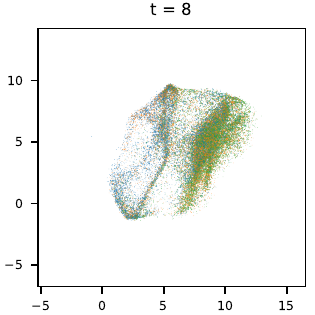}
    \includegraphics[width=0.32\linewidth]{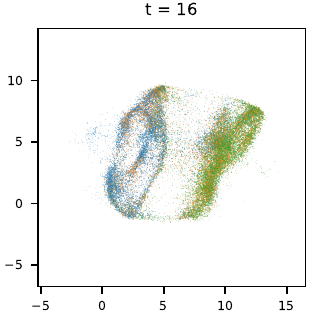}
    \includegraphics[width=0.32\linewidth]{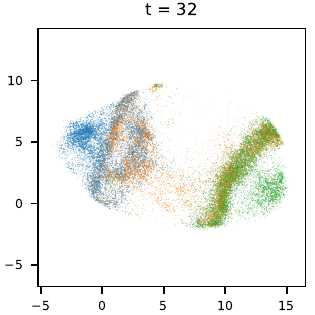}
    \includegraphics[width=0.32\linewidth]{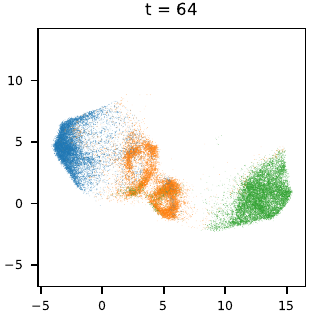}
    \includegraphics[width=0.32\linewidth]{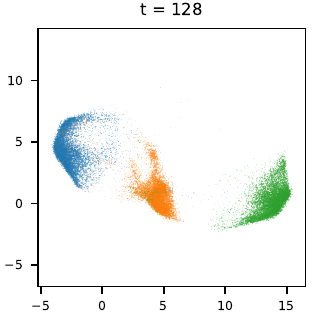}
    \caption{Internal state dynamics by class of LOOPS over time in the reduced space. Each point represents the internal state of a single particle through its position and the true class label through its color. 153,600 points are depicted: 3 classes $\times$ 100 curves/class $\times$ 512 points/curve. Video included in the supplemental materials.}
    \label{fig:umap_loops-cluster}
\end{figure}

We visualize the internal state dynamics in the reduced space by UMAP in \autoref{fig:umap_loops-cluster}.
Here, we can see the internal states are initially categorized into two clusters (top row), where the clusters mostly separate 0 Loops and 2 Loops but cannot separate 1 Loop.
The 1 Loop instances are separated at later timesteps (bottom row).
The two clusters in $t=8$--$16$ suggest that the NPA model aggregates local features (for example, line curvature, junctions, or endpoints) into meso-scale features (open or closed curve), which are later aggregated into a global output (the number of loops in the curve).

%% file: sections/50-real.tex
\section{Application to real-world datasets} \label{sec:real}
We evaluate the classification dynamics of NPA on the PointMNIST and SHREC11 benchmarks to determine how local particle interactions translate into global semantically meaningful representations. 
Our evaluation is two-fold: first, we provide a quantitative analysis of class separation over time using the sliced Wasserstein distance; second, we explore the emergent meso-scale features through an interactive 2D dimensionality reduction.
\autoref{tab:config} shows the configurations used in our experiments.

\begin{table}[b]
\centering
\caption{Experimental configurations for real-world datasets}
\label{tab:config}
\begin{tabular}{rl}
\toprule
\textbf{Category} & \textbf{Configuration} \\
\midrule

\textbf{Sliced Wasserstein distance} & \\
Projected directions & 512 \\
Direction sampling & Sobol sequence \\
Norm ($p$) & 2 \\
\midrule
\textbf{UMAP} & \\
Number of training points $N$ & 65536 \\
Training timestep range $[t_m, t_M]$ & $[0, 64]$ \\
Jitter scale $\sigma$ & 0.01 \\
\texttt{metric} & Cosine \\
\texttt{n\_neighbors} & 100 \\
\texttt{min\_dist} & 0.5 \\
\bottomrule
\end{tabular}
\end{table}

\subsection{2D digits - PointMNIST}

Here, we use PointMNIST, the point-sampled MNIST dataset for 2D point cloud classification. 
To sample point clouds from the MNIST dataset, we follow the sampling process of \citet{kim2026neural}.

\begin{figure}
    \centering
    \includegraphics[width=0.85\linewidth]{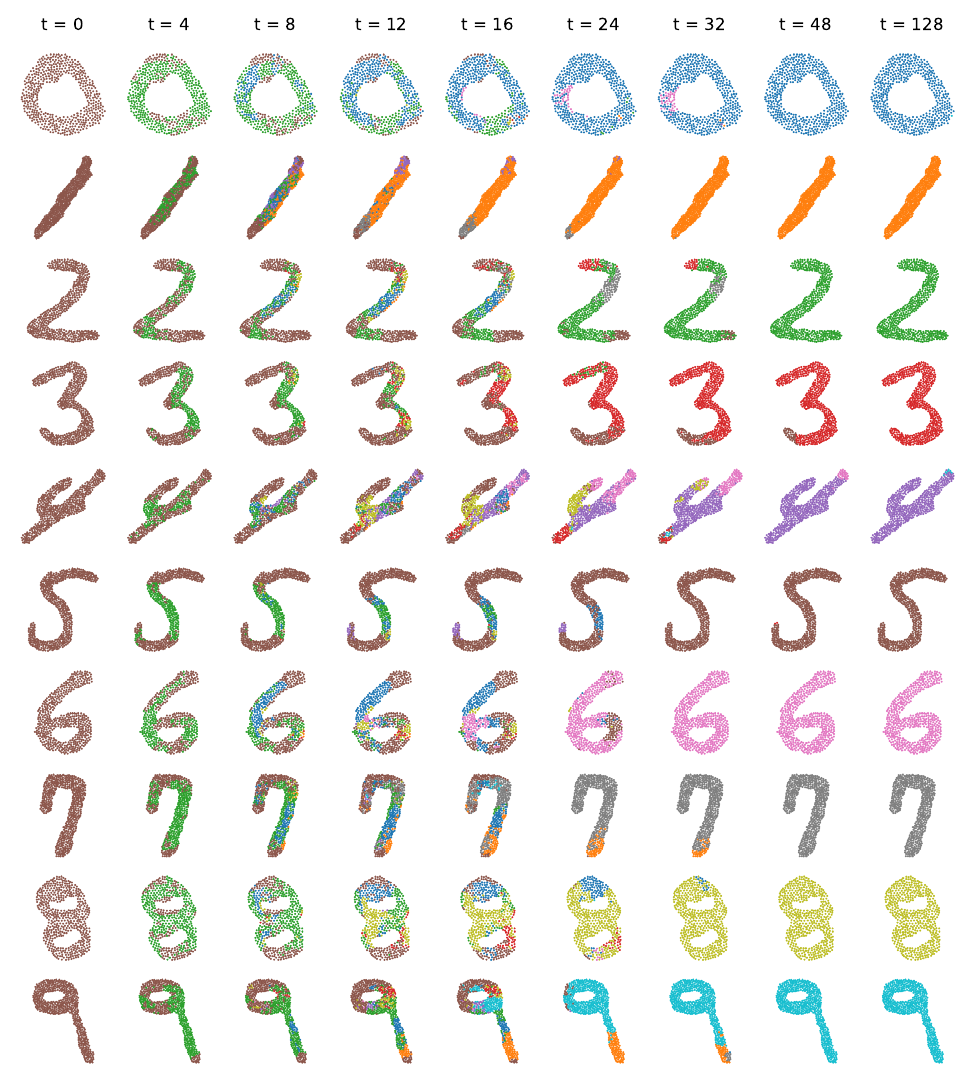}
    \caption{PointMNIST test data classification example. Video included in the supplemental materials.}
    \label{fig:classification_MNIST}
\end{figure}

For the PointMNIST dataset, the NPA model achieved 98.12\% global classification accuracy on \(10,000\) test samples after 128 steps under the same inference configuration as for the LOOPS dataset ($p_{update}=1,\,\Delta t=1/8$; see \autoref{sec:synthetic}), compared with 98.52\% accuracy under the original training configuration ($p_{update}=0.5,\,\Delta t=1$; see \autoref{sec:method:model}).
\autoref{fig:classification_MNIST} shows the evolution of local class predictions during inference.
We randomly sample 20 digits for each class, yielding 200 digits for further analysis.
The data used in this paper are shown in \autoref{tab:data-specs_MNIST}. 

\begin{table}[b]
\centering
\caption{Specifications and tensor shapes of the internal state data from the PointMNIST test dataset.} 
\label{tab:data-specs_MNIST}
\begin{tabular}{rl}
\toprule
\textbf{Data} & \textbf{Shape} \\
\midrule
Point positions & [200, 512, 2] \\
Internal states & [200, 512, 129, 16] \\
Local class predictions & [200, 512, 129, 10] \\
True class & [200] \\
\bottomrule
\end{tabular}
\end{table}

\subsubsection{Analysis of internal state dynamics}

\begin{figure}
    \centering
    \includegraphics[width=1\linewidth, trim={2in 0 2.3in 0}, clip]{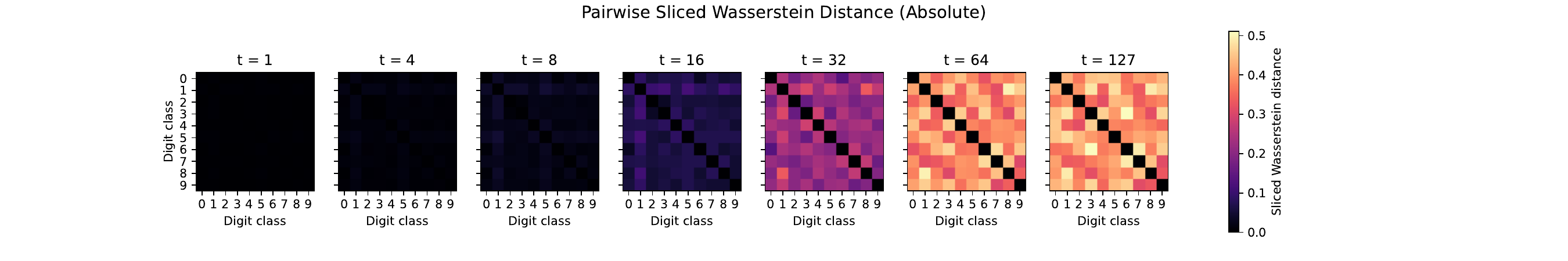}
    \includegraphics[width=1\linewidth, trim={2in 0 2.3in 0}, clip]{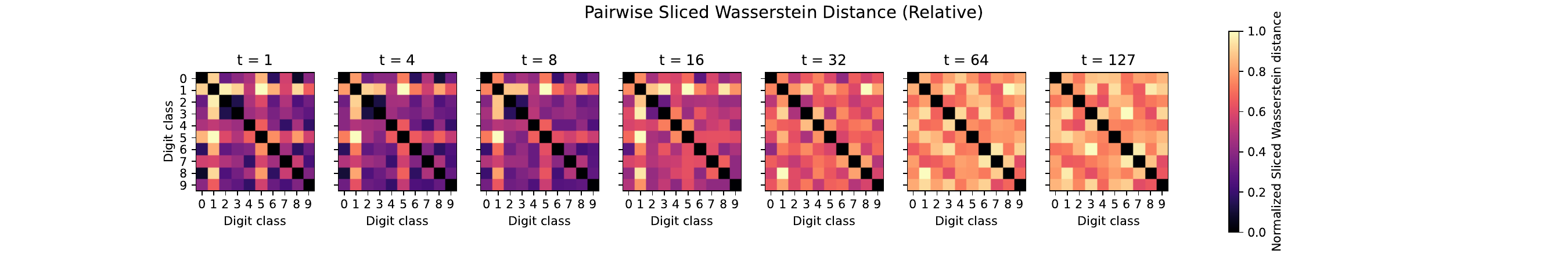}
    \caption{Absolute (top) and relative (bottom) distribution distances between classes of PointMNIST over time. Video included in the supplemental materials.}
    \label{fig:swdist-matrix_MNIST}
\end{figure}

We visualize the pairwise distances $SW_p$ by their absolute and relative magnitude in \autoref{fig:swdist-matrix_MNIST}.
On the absolute scale, we observe the distributions of classes slowly diverge over time.
We can see the variations among pairwise distances, implying that NPA distinguishes some pairs more strongly than others.

On the relative scale, these variations within the same timestep are amplified.
In this visualization, we can see how NPA differentiates between classes in the early stages when local features dominate the distribution.

\begin{figure}
    \centering
    \includegraphics[width=\linewidth, trim={2in 1.5in 0.5in 1.5in}, clip]{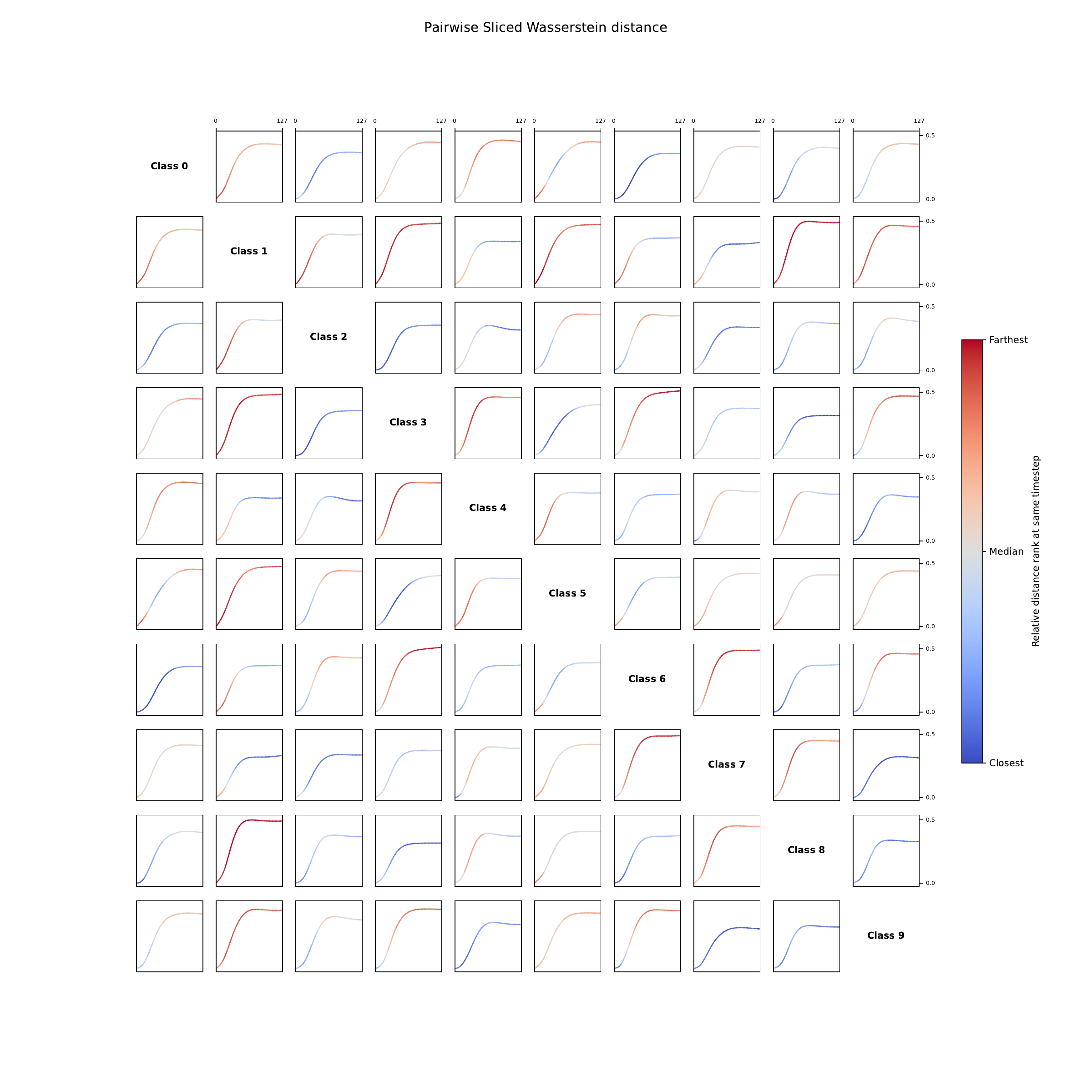}
    \caption{Sliced Wasserstein distance over time $[0, 127]$ between each pair of classes of PointMNIST. The colors indicate the relative magnitude of the distance among class pairs at a specific time. Blue and red mean closer and farther than the median, respectively. }
    \label{fig:swdist-pairwise_MNIST}
\end{figure}

For example, NPA differentiates the digit pair 1--8 earlier than the 0--8.
This can be explained by the fact that while digit 1 consists mostly straight lines, digits 0 and 8 consist of round curves, making the pair 0--8 more more difficult to distinguish than the pair 1--8 based on local features.
We plot the pairwise distances and their relative rankings over all timesteps in \autoref{fig:swdist-pairwise_MNIST}.

\begin{figure}
    \centering
    \includegraphics[width=1\linewidth, trim={0 2.9in 0 2.9in}, clip]{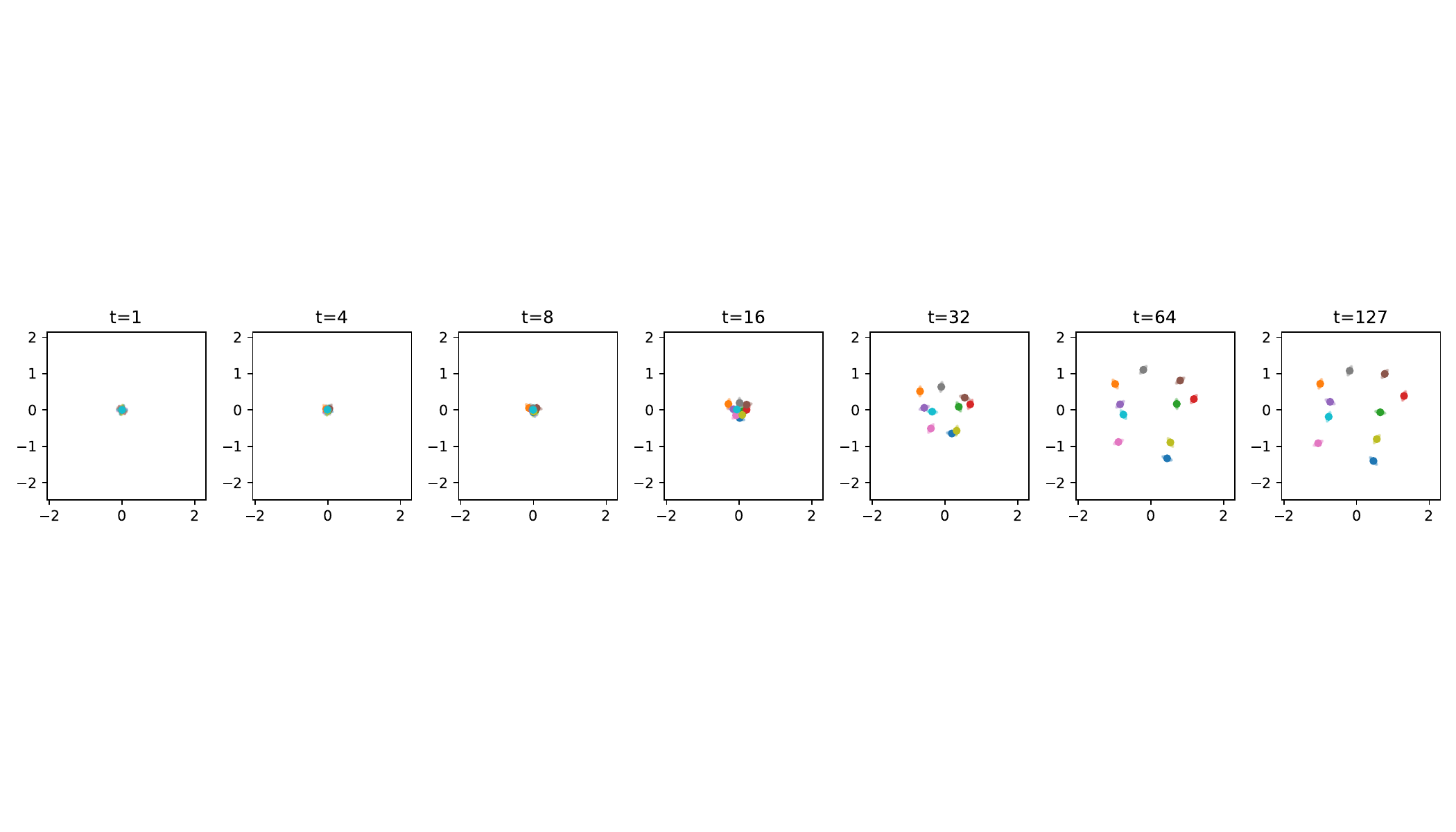}
    \includegraphics[width=1\linewidth, trim={0 2.7in 0 2.7in}, clip]{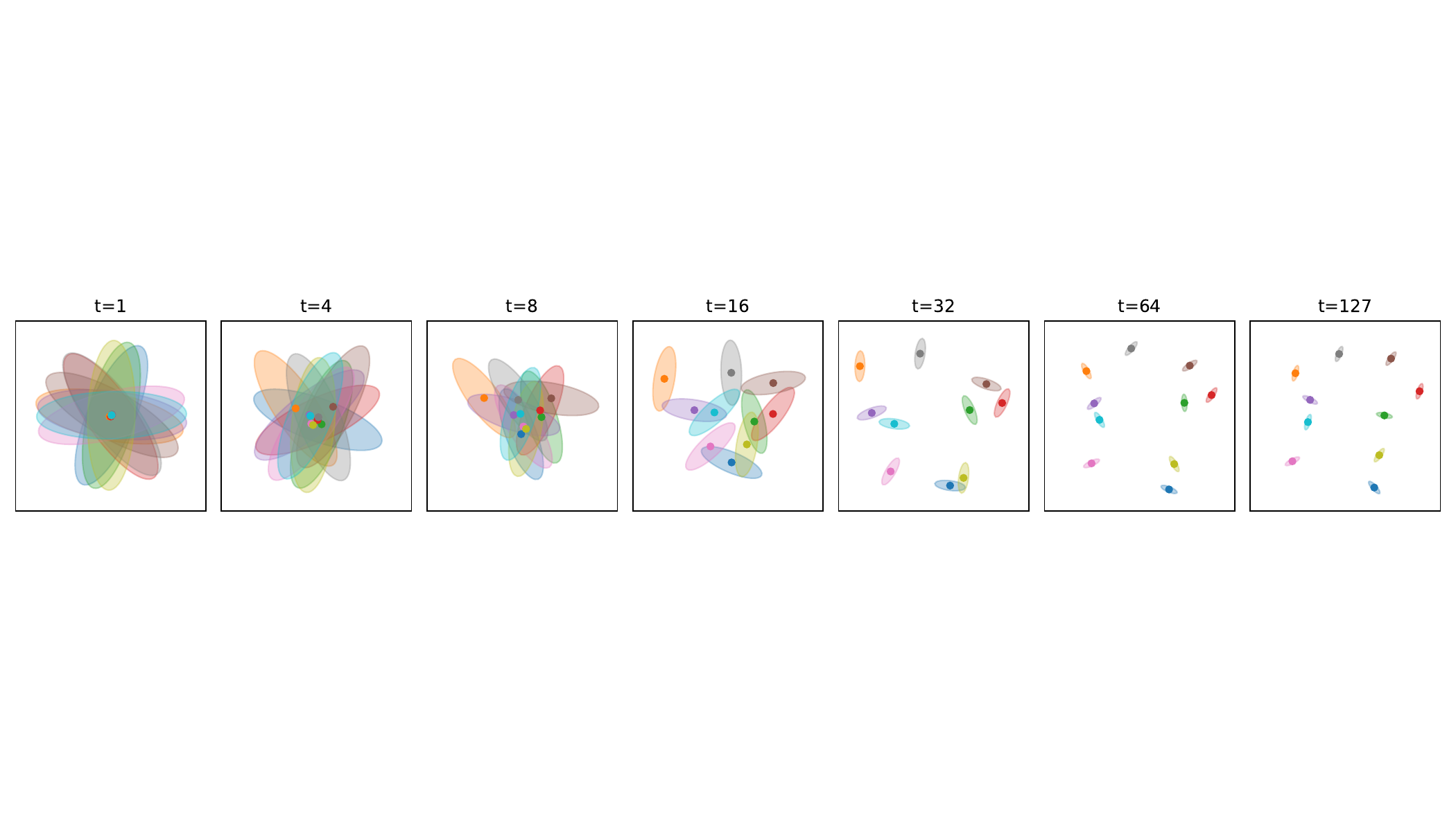}
    \caption{2D Gaussian representations matching the pairwise sliced Wasserstein distances for PointMNIST classification. Absolute scale view (top) and zoomed-in view (bottom). Video included in supplemental materials.}
    \label{fig:projected-swdist}
\end{figure}

To gain intuition for the sliced Wasserstein distances, we optimize the equivalent 2D Gaussian representation of each class to match the pairwise distances of the original 16D space, as depicted in \autoref{fig:projected-swdist}.
In this figure, the 16D internal state distributions of the classes are approximated by 2D Gaussian distributions.
It effectively visualizes how each class diverges from other classes during the early stages.
The process of optimizing these Gaussians is described in \autoref{sec:swdist-projection-process}.

\begin{figure} 
    \centering
    \includegraphics[width=0.4\linewidth]{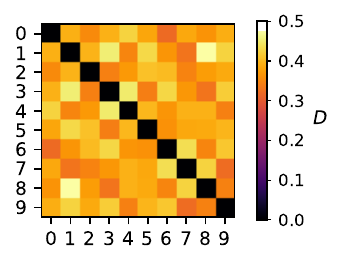} 
    \caption{Pairwise class distance matrix based on the time-integrated metric $D$ for PointMNIST classification.}
    \label{fig:D_MNIST}
\end{figure}

We summarize the temporal dynamics between classes using the time-integrated distance $D$ defined in \eqref{def:method:D} with the weighting parameter $a=3$. \autoref{fig:D_MNIST} shows the resulting pairwise distance matrix between digit classes, providing a compact overview of cumulative differences between class trajectories over the entire evolution. The results reveal similarities among digit classes throughout the evolution, while exhibiting a diverse range of dynamical relationships. 

From these results, we find that the sliced Wasserstein distance can quantify NPA's decision-making process.
Through this quantitative measure, we can observe that NPA differentiates certain pairs of digits (\textit{e.g.}, 1--8) earlier and other pairs (\textit{e.g.}, 0--8) later in its classification process.
These patterns of easy separation and confusion appear to reflect geometric differences and similarities among digits, rather than merely the randomness in model parameter initialization.
In the following section, we investigate which geometric features emerge during inference.

\subsubsection{Interactive visualization of internal state semantics}

\begin{figure}[t]
    \centering
    \includegraphics[width=\linewidth, trim={1.5in 0 2.2in 0}, clip]{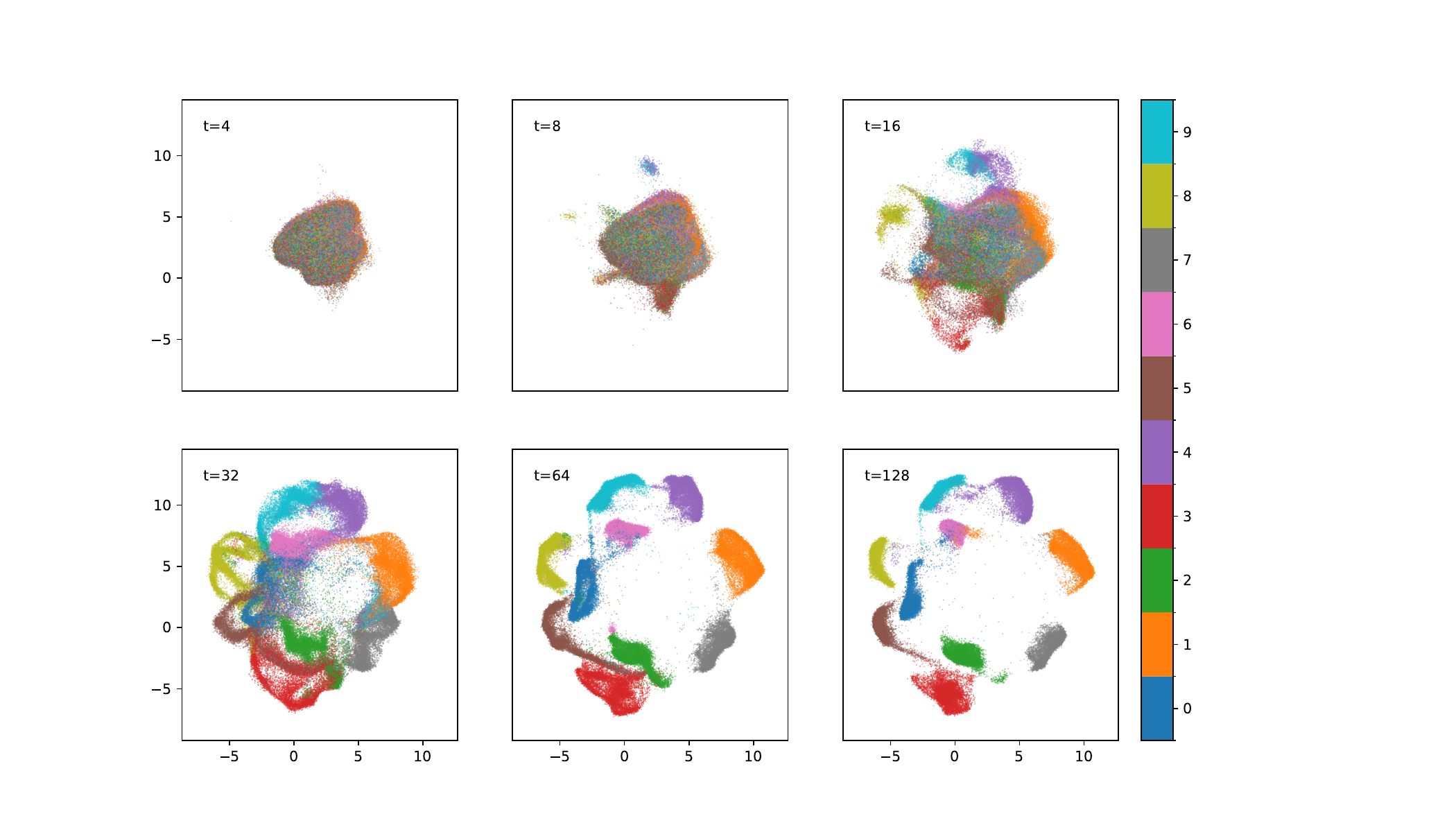}
    \caption{Internal state dynamics by digit over time on the reduced space for PointMNIST classification. Each point represents the internal state of a single particle through its position and the true class label through its color. 102,400 points are depicted: 10 classes $\times$ 20 images/class $\times$ 512 points/image. Video included in the supplemental materials.}
    \label{fig:umap-overview_MNIST}
\end{figure}

To visualize the internal states, we use UMAP to reduce $16$D latent vectors onto a $2$D plane.
\autoref{fig:umap-overview_MNIST} shows the internal state dynamics on the reduced space obtained by UMAP.
It depicts the distribution dominated by local features in the early stages (e.g., $t=4$), the emergence of meso-scale feature clusters in the middle stages ($t=8$--$16$), and the convergence of clusters according to class labels in the late stages ($t=32$--$128$).

We apply the interactive visualization application to show the correspondence between the state space and the image space.
By selecting a subregion in the state space, the application visualizes the corresponding points in the image space.
By doing so, the semantic information of the selected region in the state space can be deciphered.

\begin{figure*}[p]
    \centering
    \includegraphics[width=0.75\linewidth]{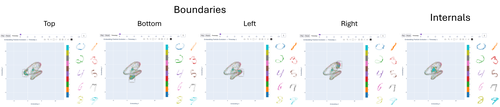}
    \caption{Internal state clusters at $t=1$ for PointMNIST classification. Points are differentiated by their local geometries.}
    \label{fig:vis-t1}
    
    \includegraphics[width=0.75\linewidth]{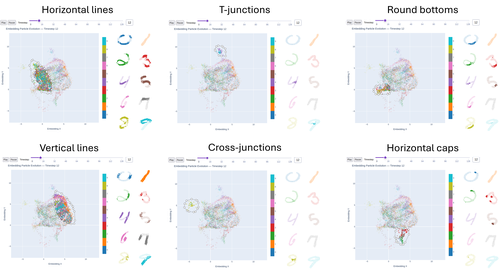}
    \caption{Internal state clusters at $t=12$ for PointMNIST classification. Meso-scale features, such as lines, junctions, curves, and caps, emerge without supervision.}
    \label{fig:vis-t12}
    
    \includegraphics[width=0.75\linewidth]{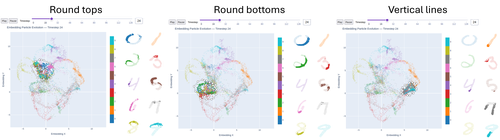}
    \caption{Internal state clusters at $t=24$ for PointMNIST classification. While classes converge, clusters that represent geometric features but are yet to be disambiguated are still found.}
    \label{fig:vis-t24}
    
    \includegraphics[width=0.75\linewidth]{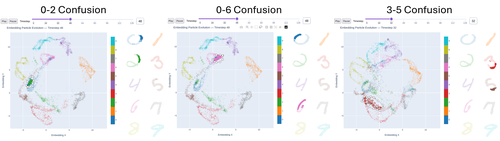}
    \caption{Internal state clusters at $t=48$ for PointMNIST classification. Among points that have mostly converged to their corresponding class, some clusters with mixed classes show which pair of digits has not been fully disambiguated and which regions in the image space correspond to this ambiguity.}
    \label{fig:vis-t48}
\end{figure*}

\autoref{fig:vis-t1} shows the internal state distribution after a single update.
Because all states are initialized to zero, points at $t=1$ can only be distinguished through the density gradient $\nabla \rho$ from \eqref{eq:npa-pde}.
Thus, the semantic information encoded in this distribution is based on the density gradient, such as whether a particle is located at the boundary or in the interior.
At $t=12$, these local geometric features are aggregated into meso-scale features, such as lines, curves, junctions, and caps, as shown in \autoref{fig:vis-t12}.
During the later stages, shown in \autoref{fig:vis-t24}--\ref{fig:vis-t48}, we can see how NPA confuses digit classes during inference by highlighting clusters containing multiple classes.

These results highlight that the internal states indeed encode not only local geometric features, such as those captured by $\nabla \rho$, but also meso-scale features through a self-organizing process driven by iterative local perception and adaptation.
This visualization is possible because NPA directly operates on the spatial data itself without first encoding it into a latent space, in contrast to Neural ODEs and diffusion models, which typically first encode spatial data into a latent space.
Since each internal state represents the state of a point in an image, rather than an entire image or an image patch, the spatial features can be localized with high precision.

\subsection{3D shapes - SHREC11}

We apply our approach to a 3D point cloud classification task.
We use the SHREC11 dataset~\citep{lian2011shrec}, which consists of 600 deformed shapes represented as meshes, with 20 shapes in each of 30 classes.
We split the original 16 training and 4 test shapes per class.
Similar to LOOPS and PointMNIST, each shape first is sampled with $8N$ uniformly random points on its surface, which are then reduced to $N$ points using farthest point sampling.

Previous models that use SHREC11 for benchmarking use initial features that require global information at first, such as xyz coordinates~\citep{wiersma2022deltaconv} or heat kernel signatures~\citep{sharp2022diffusionnet}.
To simulate truly local interactions without globally defined initial features, we remove these globally defined initial features, and set the initial states to zero.
To our knowledge, this is the first application of NCA to 3D point cloud classification.

\begin{table}[b]
\centering
\caption{Training configurations and performance for the SHREC11 dataset.}
\label{tab:shrec11-results}
\begin{tabular}{rlll}
\toprule
 & NPA & Small NPA & Graph NCA \\
\midrule
\#Parameters & 132,608 & 132,608 & 131,694 \\
\#Points ($N$) & 2048 & 1024 & 1024 \\
Kernel radius ($\epsilon$) & 0.1 & 0.2 & n/a (kNN graph with $k=16$) \\
Batch size & 32 & 8 & 8 \\
GPU memory usage (GB) & 11.3 & 2.2 & 22.9 \\
Training time (hr) & 15.3 & 3.0 & 18.8 \\
\midrule
Classification accuracy (\%) & 95.0 & 86.1 & 72.5 \\
\bottomrule
\end{tabular}
\end{table}

We train an NPA-based classification model on the SHREC11 dataset.
We also compare it with a GNN-based model, but we downscale the latter to fit GNN model within a 24 GB VRAM budget.
Therefore, we train another small NPA model for a fair comparison.
\autoref{tab:shrec11-results} shows the configurations and performance of each model.

The graph-based model requires more training time and memory due to its $O(kN)$-space connectivity matrix, where $k$ is the average number of neighbors.
In contrast, NPA uses an $O(N+M)$-space hash grid, where $M$ is the size of the hash grid and is often smaller than $N$, resulting in much more efficient memory usage.
Furthermore, graph operations have limited robustness to sampling variations.
On the other hand, the SPH operations in NPA provide sampling robustness, allowing the model to learn geometric features more effectively.

\begin{figure}
    \centering
    \includegraphics[width=\textwidth]{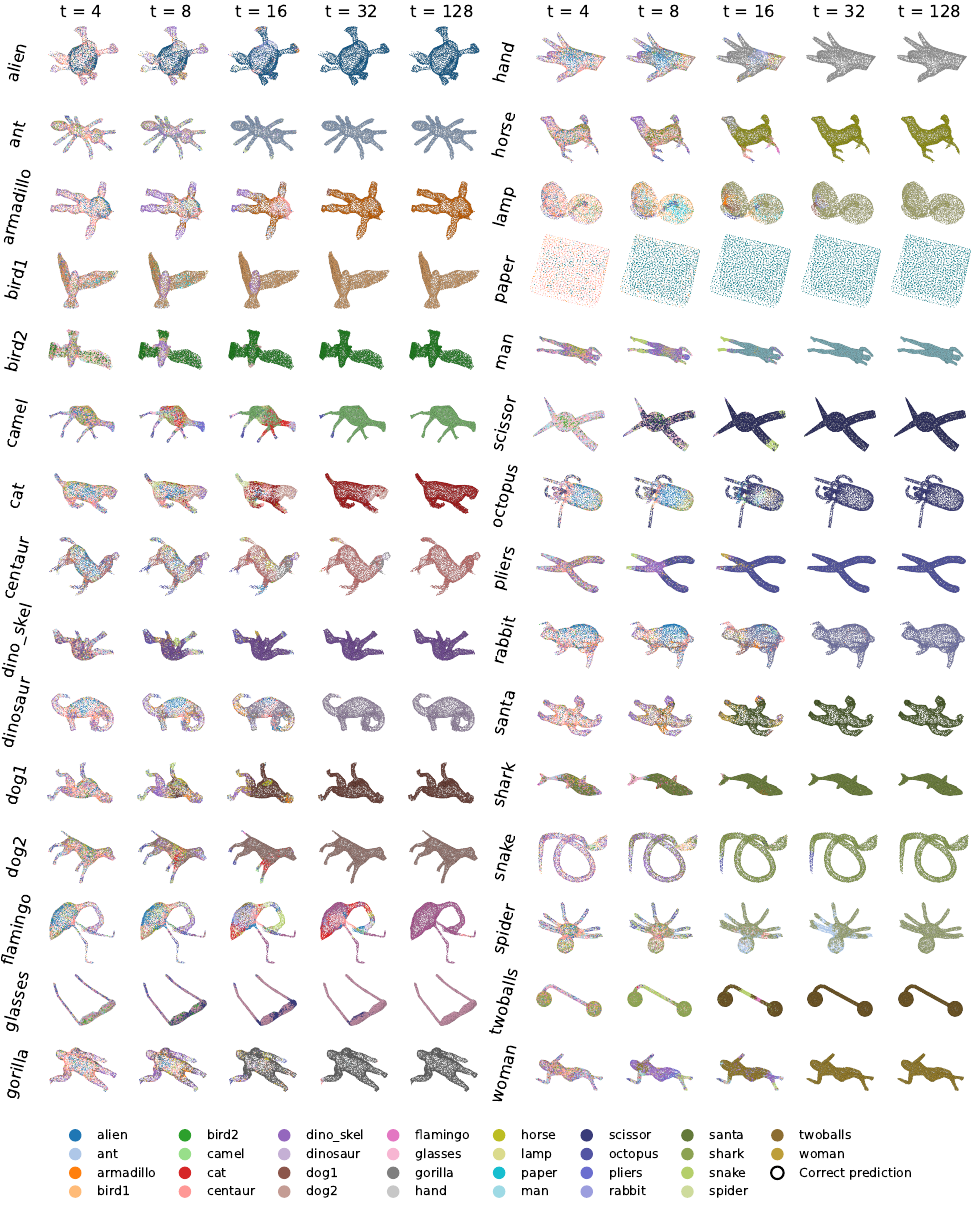}
    \caption{SHREC11 classification example.}
    \label{fig:classification_SHREC}
\end{figure}

\autoref{fig:classification_SHREC} visualizes the classification process for one test sample from each class.
In this figure, we can see how the class belief spreads spatially over time.
For example, in both \texttt{bird1} and \texttt{bird2}, the consensus spreads from the wings, one of their defining features.
However, the locations where the consensus emerges do not necessarily correspond to those of the distinguishing features; they may simply be where meso-scale features emerge from aggregated local features.

For the internal state data for SHREC11 classification, we keep the inference configuration the same as the training configuration ($p_{update} = 0.5, \Delta t = 1$; see \autoref{sec:method:model}), unlike in the LOOPS and PointMNIST experiments. This is because the performance of 3D classification degrades sharply as the inference configuration deviates from the training configuration.
For effective visualization, we choose 12 classes, which include the 3 closest and 3 farthest class pairs by sliced Wasserstein distance among all distinct pairs of 30 classes.

\subsubsection{Analysis of internal state dynamics}

\begin{figure} 
    \centering
    \includegraphics[width=0.55\linewidth]{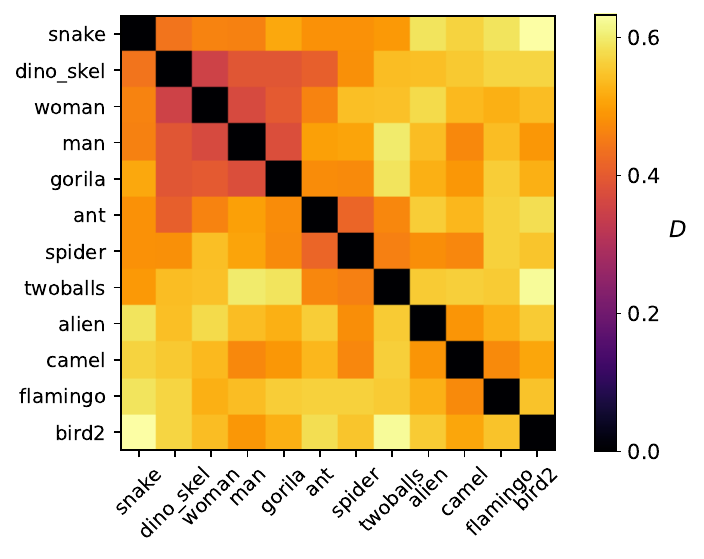} 
    \caption{Pairwise class distance matrix based on the time-integrated metric $D$ for selected classes in SHREC11 classification. }
    \label{fig:D_SHREC}
\end{figure}

We present a summary of the internal dynamics between classes using the distance $D$ (see \eqref{def:method:D}) with the weighting parameter $a=5$ in \autoref{fig:D_SHREC}.
The classes in the figure are ordered using optimal leaf ordering~\citep{bar2001fast} to better reveal the clusters.
The relatively small distances among \texttt{dino\_skel}--\texttt{woman}--\texttt{man}--\texttt{gorilla} suggest similarities in their internal state trajectories.
One possible explanation is that shared geometric structures, such as quadrupedal or humanoid prototype, emerge during inference.
Similarly, the proximity of \texttt{ant}--\texttt{spider} can be explained by their shared body structure with eight appendages.

\subsubsection{Visualization of internal state semantics}

\begin{figure}
    \centering
    \includegraphics[width=0.32\linewidth]{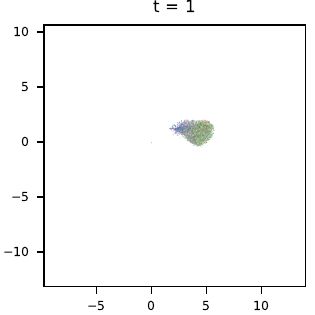}
    \includegraphics[width=0.32\linewidth]{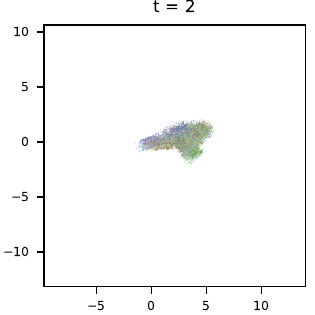}
    \includegraphics[width=0.32\linewidth]{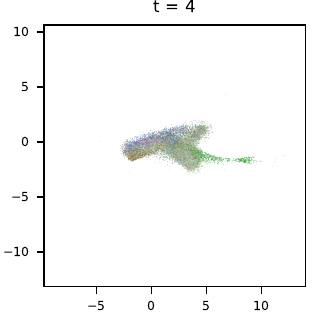}
    \includegraphics[width=0.32\linewidth]{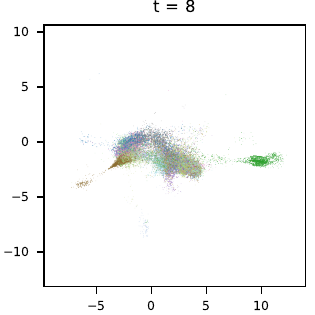}
    \includegraphics[width=0.32\linewidth]{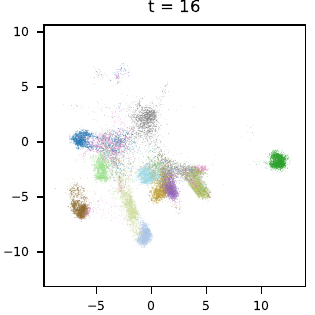}
    \includegraphics[width=0.32\linewidth]{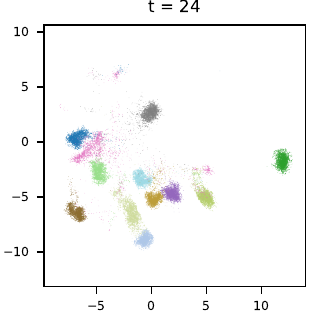}
    \includegraphics[width=0.32\linewidth]{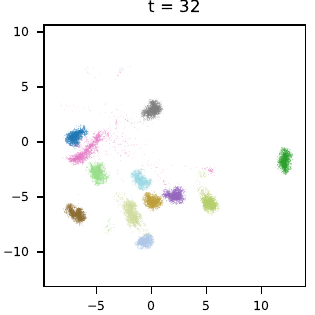}
    \includegraphics[width=0.32\linewidth]{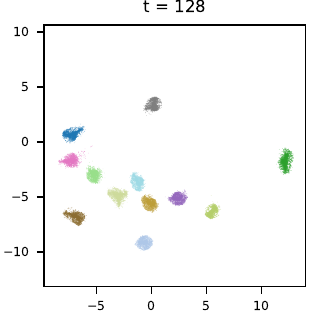}
    \includegraphics[width=0.32\linewidth]{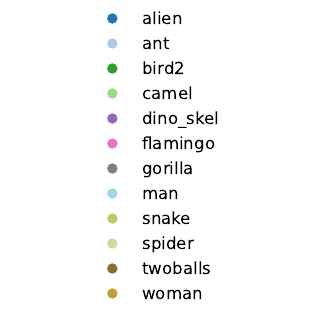}
    \caption{Internal state dynamics of selected instances from the SHREC11 test dataset over time on 2D UMAP-reduced space. 24,576 points are depicted: 12 classes $\times$ 1 shape/class $\times$ 2048 points/shape. Video included in the supplemental materials.}
    \label{fig:umap-overview_SHREC}
\end{figure}

We visualize the semantics of the internal states of selected classes in the UMAP-reduced space, as shown in \autoref{fig:umap-overview_SHREC}.
In the early stages $t=1$--$4$, the internal state distributions of different classes largely overlap.
This is because as all points initially have identical zero $s_i$, the only differentiating feature is the local point density gradient $\nabla \rho _i$, which corresponds to the local geometry.
At $t=4$--$16$, we can see that the class groups identified in \autoref{fig:D_SHREC}, \texttt{dino\_skel}--\texttt{woman}--\texttt{man}--\texttt{gorilla} and \texttt{ant}--\texttt{spider}, have overlapping distributions.
This is consistent with the small time-integrated distances between these classes, whose internal states share similar representations during inference.
As classification progresses, the distributions become more separated, and by $t=128$ the internal states form class-specific clusters.

Together, these results demonstrate that our quantitative and visualization methods can be applied to NPA dynamics on 3D point clouds.

%% file: sections/60-conclusion.tex
\section{Conclusion}

In this paper, we investigate the inner workings of learned self-organization in NPA by analyzing and visualizing its internal state dynamics across synthetic (LOOPS) and real-world (PointMNIST and SHREC11) datasets.
Our techniques provide insights into the internal dynamics of NPA as follows:
\begin{itemize}
      \item Sliced Wasserstein distances explain the overall decision-making behavior of NPA by quantitatively measuring progressive class separation and dynamical similarities across classes.
      \item Dimensionality-reduction-based visualization allows us to discover emergent meso-scale features during inference and interactively interpret their semantics in the spatial domain.
\end{itemize}

Across all three datasets, we observe a hierarchical self-organization process in which internal states evolve from local geometric features, initially driven by the density gradient $\nabla\rho_i$, to emergent meso-scale structures and, ultimately, class-specific representations.
We find that NPA's explicit spatiotemporal continuity makes its internal decision-making patterns more interpretable and transparent.
Rather than interpreting discrete layers or individual neurons, our framework bridges mechanistic interpretability and graphics by enabling quantitative analysis and interactive visualization of continuous spatiotemporal state dynamics.
More broadly, we believe this framework can benefit researchers in Artificial Life, mechanistic interpretability, and decentralized computing (e.g., swarm robotics and programmable matter) by providing a foundation to debug, understand, and ultimately engineer transparent self-organizing systems whose local rules reliably produce desired global behaviors.

While our method provides valuable insights into the trajectories of NPA's internal states and the semantic features along such paths, it has yet to answer what steers these trajectories.
We leave this causal analysis, involving a deeper investigation into the neural network $f_\theta$ in \eqref{eq:npa-adaptation}, as future work.

%% file: sections/A0-appendix.tex
\section{Temporal weighting function}
\label{appendix:w}

In this section, we consider the temporal weighting function $w$ given by \eqref{def:method:w} in \autoref{sec:method:quantitive}. For simplicity, we let $T=1$. Since the normalization constant $C$ in \eqref{def:method:w} is
\begin{align}
    C = \int_0^1 t(1-t)^a dt = \frac{1}{(a+1)(a+2)},
\end{align}
we rewrite $w$ as
\begin{align}
    w(t) = (a+1)(a+2){t(1-t)^a}.
\end{align}
The function $w$ satisfies $w(0)=w(1)=0$, is nonnegative on [0,1], and attains its maximum at $t=1/(a+1)$. Hence, as $a$ increases, the peak of $w$ moves toward $t=0$, emphasizing earlier stages of the dynamics in the computation of $D$ (see \eqref{def:method:D}). 

To quantify this temporal emphasis, we define the cumulative mass function of $w$ by
\begin{align}
    I(x) &= \int_0^x w(t) dt\\
    &= 1-(1+(a+1)x)(1-x)^{a+1}.
\end{align} %
For example, when $a=3$, $I(2/3) \approx 0.9543$; thus, more than 95\% of the total weight is assigned to the first two-thirds of the time interval. The choice of $a=3$ for PointMNIST dataset therefore reflects the observation in \autoref{fig:swdist-matrix_MNIST} that the final stage of the classification process contributes little to the overall dynamics. For the LOOPS and SHREC11 dataset, we use $a=7$ and $a=5$, respectively.

From a Bayesian perspective, the weighting function $w$ in \eqref{def:method:D} may be viewed as a prior-like component in the construction of the metric $D$. In this view, the choice of the shape parameter $a$ can be informed by empirical observations of the convergence behavior of class trajectories.

%% file: sections/B0-appendix.tex
\section{Numerical approach to computing sliced Wasserstein distance} %
\label{appendix:sampling}

Monte Carlo approximation of \eqref{def:method:SW} is
\begin{align}
SW_p(\mu,\nu)
\approx
\left(
\frac{1}{N}
\sum_{i=1}^{N}
W_p\left(P_{\theta_i}\#\mu,\,
P_{\theta_i}\#\nu\right)^p
\right)^{1/p},
\end{align}
where $\{\theta_i\}_{i=1}^N \subset \mathbb{S}^{d-1}$ are sampled projection directions over $\mathbb{S}^{d-1}$. 
The sampling of $\{\theta_i\}_{i=1}^N$ involves two design choices: (a) which sampling technique to use, and (b) how many sampling directions $N$ are needed.

\begin{figure}
    \centering
    \includegraphics[width=1\linewidth]{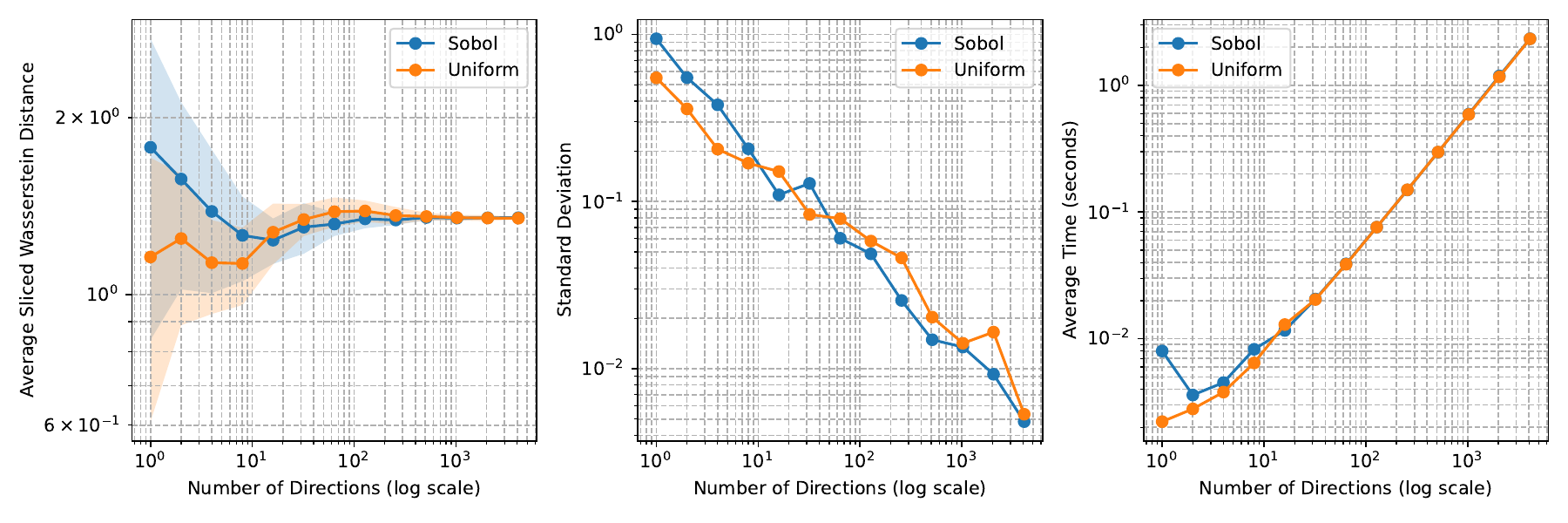}
    \caption{Variations and performance of sliced Wasserstein distance by the number of directions and direction sampling strategies. We compute the sliced Wasserstein distance between 65,536 samples from each of two 16D Gaussians with different means and covariance matrices.}
    \label{fig:direction-stats}
\end{figure}

We tested the uniform random sampler and Sobol sequence-based low-discrepancy sampler over a wide range of numbers of projection directions.
\autoref{fig:direction-stats} shows how $SW_p$ fluctuates depending on the number of directions used.
We find $512$ or more directions can provide sufficiently small variance for 16D distributions. 
We adopt Sobol sequence sampling~\citep{sobol1967distribution}, although its performance is only marginally better than that of uniform random sampling when using 64 or more directions.

Using this finite-direction approximation of $SW_p$ with Sobol sequence sampling, we keep the computation tractable in both feature spaces of 16D (LOOPS and PointMNIST) and 32D (SHREC11).

%% file: sections/C0-appendix.tex
\section{2D Gaussian representation optimization from pairwise sliced Wasserstein distances}
\label{sec:swdist-projection-process}

For PointMNIST dataset, given a set of 16D internal state distributions per class $\{\mathbf{S}_i\}$ and their pairwise sliced Wasserstein distances $d_{ij}$, we optimize a corresponding set of 2D Gaussian distributions $\{\mathbf{S}_i^*=\mathcal{N}(\mu_i, \Sigma_i)\}$ whose pairwise distance $d^*_{ij}$ approximates $d_{ij}$.
The result is shown in \autoref{fig:projected-swdist}, and this section explains the process of optimizing these Gaussians.

We first initialize 10 Gaussians $\mathcal{N}(\mu^0_i, \Sigma^0_i)$ with $\mu_i=(0,0), \Sigma_i=[0.1, 0; 0, 0.03]$.
At each time step $t>0$, we define the Gaussians $\{\,\mathcal{N}_i = (\mu^t_i, \Sigma^t_i)\,\}$ as follows:
\begin{align}
\mu^t_i &= \mu^{t-1}_i + \epsilon \\
\Sigma^t_i &= \mathbf{R}(\epsilon)\Sigma^{t-1}_i\mathbf{R}(\epsilon)^\mathsf{T},
\end{align}
where $\epsilon \sim \mathcal{N}(0, 10^{-6})$ is a symmetry-breaking noise, and $\mathbf{R}(\theta)$ is a 2D rotation matrix by an angle $\theta$.
We then compute pairwise 2D sliced Wasserstein distance $SW_p(\mathcal{N}_i, \mathcal{N}_j)$ using 512 uniformly sampled directions in 2D, resulting in the pairwise distance matrix $D^t$ at time $t$.

Given the original pairwise distance matrix $\bar{D}^t$ in 16D, we solve the following optimization
\begin{align}
    \arg\min_{\mu^t_i, \Sigma^t_i} |D^t - \alpha \bar{D}^t|_1 
\end{align}
using AdamW optimizer.
We scaled the original distance matrix by $\alpha=\sqrt{8}$ according to the dimensionality difference.

After convergence, we project each $\Sigma^t_i$ onto the set of matrices of the form $\mathbf{R}(\theta)\Sigma^0_i\mathbf{R}(\theta)^\mathsf{T}$, thereby keeping the eigenvalues constant.
Optimizing $\Sigma$ with full degrees of freedom can lead to undesirable stretching, so we restrict its degrees of freedom to rotation alone.
We sequentially optimize the 2D Gaussian representations until the final frame.